\documentclass{article}

\usepackage{PRIMEarxiv}
\usepackage{booktabs,tabularx}
\usepackage[utf8]{inputenc} 
\usepackage[T1]{fontenc}    
\usepackage{hyperref}       
\usepackage{url}            
\usepackage{booktabs}       
\usepackage{amsfonts}       
\usepackage{nicefrac}       
\usepackage{microtype}      
\usepackage{lipsum}
\usepackage{fancyhdr}       
\usepackage{graphicx}       
\usepackage{natbib}
\graphicspath{{media/}}     

\title{Frontier Vision-Language Models Exhibit Jagged Performance Across Varied Representations of the Same Task
}

\author{%
    Pranav Guruprasad$^{1,2}$ \quad Arushi Jain$^{2}$ \quad Sean Rivera$^{2,3}$ \quad Helen Lu $^{2}$ \\
    \textbf{Brayan Njoroge}$^{2}$ \quad \textbf{Harshvardhan Sikka}$^{1,2,4}$ \\
    $^{1}$Fig \quad $^{2}$Manifold Research Group \quad $^{3}$Tufts University \quad $^{4}$Georgia Institute of Technology \\
    \texttt{pranav@fig.inc} \\
  } 

\begin{document}
\maketitle

\begin{abstract}
Evaluating frontier AI agents in interactive environments requires assessing not only their ability to reach a goal, but also how they interpret observations, execute actions, and respond to changing environmental states. We develop a mechanism-rich maze substrate to probe multi-step planning and action execution in an interactive environment. Using 15 mazes, we evaluate three frontier models (Claude Opus 5.5, GPT-6 Astra, and Kimi K3) across five representations: coordinate-based natural language, ASCII, JSON, 2D top-down images, and 3D egocentric observation interfaces. Across 225 episodes, models solve 132/135 under textual observations but only 53/90 under visual observations, with substantial differences between models and visual interfaces. Trajectory-level analysis reveals failures in mechanism interaction, repetitive navigation, and inefficient route selection that aggregate success rates do not capture. Even when models achieve identical completion rates, they differ considerably in action efficiency, robustness to termination criteria, and compute utilized. Our findings highlight the importance of evaluating interactive agents across varied representations of an environment and examining their execution behavior beyond task completion.
\end{abstract}

\section{Introduction}
\label{sec:introduction}

Evaluating frontier AI agents requires understanding how
they reason and act in unfamiliar environments over
multiple steps. Agents must interpret observations,
discover how their environment works, plan sequences
of actions, and recover from mistakes. These capabilities
are particularly important in environments where
information is incomplete, rules are not explicitly
provided, and successful execution requires sustained
interaction. A central question is whether an agent's
capabilities remain reliable when similar underlying
problems are encountered through different forms of
observation and interaction.

MultiNet investigates these capabilities through
controlled interactive environments. An early preview of this benchmark ~\citep{guruprasad2026multinet}
introduced a two-dimensional maze substrate with
object dependencies, distractors, and ordered subgoals.
Despite strong general capabilities, the evaluated
frontier models rarely completed these tasks, with
particularly pronounced difficulties in operating
switch-gate mechanisms whose functioning was not explained to the models. Our previous work demonstrated the value
of separating interaction failures from aggregate
task outcomes, while motivating the development of
environments that require exploration and a large number of ordered actions to be taken in order to reach a goal.

Building on this foundation, we extend the maze
substrate with mechanisms that introduce additional
planning and execution requirements. Agents must
collect keys to unlock doors, activate switches to
open gates, navigate portals connecting distant
locations, and handle tiles that reset, temporarily
freeze, or redirect movement. These mechanisms
can create dependency chains, dynamic state changes,
and alternative routes to the goal. More importantly,
the same underlying maze can be presented through
different observation interfaces without changing
its transition dynamics or the objective.

We use this property to study the relationship between
environment representation and interactive performance.
Three frontier models (Claude Opus 5.5, GPT-6 Astra,
and Kimi K3) are evaluated on 15 mazes across
five interfaces: coordinate-based natural language,
ASCII, JSON, 2D top-down images, and 3D egocentric
observations with an initial global map. Our results
reveal substantial differences in task completion
and execution behavior across these interfaces.
These comparisons offer an initial investigation
of representation-dependent competence within a
shared task substrate, contributing toward the
broader goal of evaluating agent generalization
across interactive domains.

Our main contributions with this work are:

\begin{itemize}
    \item \textbf{Open-source long-horizon interactive environment as a benchmark}
    We extend our previous version of MultiNet with compositional mechanisms
    supporting object dependencies, non-local
    transitions, progress-disrupting events, and
    time-varying dynamics. We release the environment,
    evaluation code, and interactive demonstrations
    through the project repository
    (\url{https://github.com/ManifoldRG/MultiNet-v2.0})
    and website (\url{https://multinet.ai/}).

    \item \textbf{Cross-domain evaluation.}
    We evaluate three frontier models on
    interactive tasks across five textual and visual
    observation interfaces, examining the consistency
    of their performance under different presentations
    of the same environment.

    \item \textbf{Trajectory-level behavioral analysis.}
    We investigate navigation, mechanism interactions,
    dependency execution, and route selection alongside
    execution efficiency, robustness to termination
    criteria, and computational expenditure, identifying
    behavioral differences not captured by aggregate
    success rates.
\end{itemize}

\section{Related Work}
\label{sec:related_work}

\subsection{Interactive Environment Benchmarking}

Interactive benchmarks assess agents through sequences of observations and actions rather than isolated predictions. BabyAI~\cite{chevalierboisvert2019babyai} studies navigation and compositional instruction following in grid worlds, while MiniHack~\cite{samvelyan2021minihack} offers configurable environments with varied objects and interaction rules. ScienceWorld~\cite{wang2022scienceworld} evaluates procedural reasoning in text-based environments, and AgentBench~\cite{liu2024agentbench} examines language-model agents across multiple interactive tasks. More recent benchmarks, including BALROG~\cite{paglieri2025balrog} and EmbodiedBench~\cite{yang2025embodiedbench}, expose difficulties in game-based planning, visual grounding, and low-level action execution. These benchmarks generally present each environment through a single observation format, or, where they vary the format, compare language-only and vision-language inputs and report aggregate success or progress scores. MultiNet differs in two respects. First, every maze is presented through five observation interfaces while its layout, mechanisms, action space, and objective remain identical, so differences in performance can be attributed to how the environment is presented rather than to the task itself. Second, every maze has an executable BFS-optimal reference, which allows each trajectory to be compared with the shortest solution and failures to be located in navigation, mechanism operation, or route selection.

Our early preview of this benchmark~\cite{guruprasad2026multinet} introduced an interactive 2D maze substrate with key--door and switch--gate dependencies, distractors, and executable BFS references. Its analysis identified navigation and mechanism-interaction failures that aggregate success rates alone could not explain. That study fixed the observation interface to 2D images. This work extends the substrate with non-local, progress-disrupting, and time-varying mechanisms, and asks a different question: whether a model that solves a maze under one presentation also solves it under another.

\subsection{Cross-Domain Generalization and Observation Representations}

Navigation and interactive planning have been studied using textual, symbolic, and visual observations. ALFWorld~\cite{shridhar2021alfworld} connects text-based and embodied versions of household tasks, using the text environment to learn policies that are then executed in the embodied one. LangNav~\cite{pan2024langnav} investigates language as a perceptual representation and its use in transferring navigation policies between environments, while Room-to-Room~\cite{anderson2018r2r} evaluates navigation from egocentric visual observations guided by natural-language instructions. These works use one representation to support learning or acting in another. MultiNet instead evaluates frontier models zero-shot on the same task under each representation independently, and measures whether their competence remains consistent across them.

MazeBench~\cite{pappas2026mazebench} is particularly relevant to our study of maze-solving capabilities in frontier AI models. Agents play a single connected 3D world of 256 rooms as one long run, discovering unexplained mechanics such as pushable boxes, ice, and gates while collecting 100 gems, and the same world can be observed as rendered images, ASCII, or a JSON list of visible objects. It measures sustained exploration and learning over very long horizons, and allows agents to undo moves, reset rooms, teleport to visited rooms, and use coding sandboxes. MultiNet differs in what it holds fixed and what it measures. Rather than one large world, it uses 15 independent mazes, each containing a controlled combination of mechanisms and an executable BFS-optimal solution, so every episode can be scored against the shortest solution and failures can be attributed to specific mechanisms. Its five interfaces also vary the form of the information itself, from complete symbolic descriptions of the maze state in coordinate text, ASCII, and JSON, to a 2D overhead image, to a 3D egocentric view, whereas MazeBench's modes render the same camera-dependent view in different formats. Finally, the comparison across interfaces is the central measurement of MultiNet: every model is evaluated on every maze under every interface, zero-shot, without tools or undo, and under a fixed action budget, so differences between interfaces reflect the model rather than the harness. The two benchmarks are therefore complementary: MazeBench tests how far agents can progress through a large world over millions of tokens, while MultiNet tests whether their competence on a fixed task holds when that task is presented differently.

Rodriguez Salgado~\cite{rodriguezsalgado2026pixels} studies the gap between visual and textual maze solving directly. Given static maze images, models frequently fail, yet succeed on matched text grids, and their successful solutions from images often convert the image into a grid and search it in text, which suggests that high maze accuracy does not by itself indicate visual planning. Our results are consistent with this gap in an interactive setting: all three models solve nearly every maze from text, while Kimi K3 solves none from images. Because MultiNet's mazes are solved one action at a time, with mechanisms that change the environment state, they also show that the gap extends from producing a solution to executing one, and that it is not uniform across visual interfaces: Opus 5.5 and Astra both solve more mazes in 3D than in 2D, despite the 2D view showing the complete maze after every action.

Closer to our setting, iVISPAR~\cite{mayer2025ivispar} evaluates interactive sliding-tile puzzles through text, 2D, and 3D observations, reporting representation-dependent performance despite matched puzzle structure. MARBLE~\cite{jiang2026marble} studies interactive spatial planning in 2D and 3D puzzle environments, comparing visual observations with structured spatial-state information and varying planning horizon. These benchmarks establish the importance of matched representation comparisons. Our evaluation complements them with a substrate of interacting mechanisms, including dependency chains and time-varying tiles, five observation protocols with a common action space, and trajectory-level diagnostics of navigation, object interactions, route selection, and execution efficiency against an executable optimal reference. This is a controlled study of representation dependence within a task substrate, rather than a direct test of transfer between distinct task domains.

\section{Experimental Design}
\label{sec:experimental_design}
We evaluate frontier AI models on a set of
interactive maze tasks presented through five observation
interfaces: three text-based representations (natural language, ASCII, and JSON) and two visual representations (2D top-down and 3D egocentric views). By preserving the underlying maze
layouts, mechanisms, and task objectives, this setup
enables controlled comparisons of model performance
and behavior across different domain projections of the same environment.

\subsection{Maze Substrate and Task}
\label{sec:maze_substrate}

We build on the deterministic grid-based maze environment
introduced in our previous work~\citep{guruprasad2026multinet},
which combines spatial navigation with causal reasoning to solve the interactive
mechanisms and reach the final goal, while supporting executable
BFS-optimal reference trajectories. This work retains
the underlying task structure while extending the
available mechanisms and introducing multiple
domain projections.

The agent begins each episode at a fixed position
and orientation and interacts through seven discrete
actions: \texttt{TURN\_LEFT}, \texttt{TURN\_RIGHT},
\texttt{MOVE\_FORWARD}, \texttt{PICKUP},
\texttt{DROP}, \texttt{TOGGLE}, and \texttt{DONE},
where the last action is a no-op. Movement is
egocentric, and each executed action consumes one
timestep, including actions that produce no effective
state change. After each action, the agent receives
an updated observation through its assigned interface.
Agents are provided with the task objective and
available actions but not the rules governing
individual mechanisms, which must be inferred
through interaction.

\subsection{Environment Mechanisms}
\label{sec:mechanisms}

The maze substrate incorporates four families of
mechanisms: state-dependent dependencies, non-local
transitions, progress-disrupting mechanisms, and
time-varying dynamics. Table~\ref{tab:mechanisms}
summarizes their operational behavior and the
capabilities they are designed to probe.

Mechanisms can interact to create ordered dependencies
or alternative routes to the goal. Importantly, the
presence of a mechanism does not imply that it must
be used: portal shortcuts, for example, may bypass
parts of an otherwise necessary dependency chain.

\begin{table}[!htbp]
\centering
\small
\caption{Environment mechanisms, their operational
behavior, and the capabilities they are designed
to probe.}
\label{tab:mechanisms}
\begin{tabularx}{\linewidth}{
    @{}p{0.21\linewidth}XX@{}
}
\toprule
\textbf{Mechanism} &
\textbf{How it works} &
\textbf{What it tests} \\
\midrule

\multicolumn{3}{@{}l}{
\textit{State-dependent dependencies}
} \\

Key-door &
A key is collected using \texttt{PICKUP}; an adjacent, correctly oriented agent unlocks its matching door using \texttt{TOGGLE}, consuming the key. &
Object and color association, inventory tracking,
and ordered subgoal planning. \\

Switch-gate &
The agent must stand on the switch and execute \texttt{TOGGLE} to change its associated gate's state. &
Affordance discovery, mechanism state tracking
and interaction execution. \\

\addlinespace
\multicolumn{3}{@{}l}{
\textit{Non-local transitions}
} \\

Portal &
Entering a portal transports the agent to its paired endpoint. &
Non-local spatial reasoning and
shortcut planning. \\

\addlinespace
\multicolumn{3}{@{}l}{
\textit{Progress-disrupting mechanisms}
} \\

Death tile &
Resets the environment state without resetting
the elapsed action count. &
Hazard avoidance, recovery, and
planning under a limited budget. \\

Frozen tile &
Temporarily renders five actions
ineffective while still consuming the budget. &
Handling delayed execution and
maintaining plans through disruption. \\

\addlinespace
\multicolumn{3}{@{}l}{
\textit{Time-varying dynamics}
} \\

Rotating tile &
Rotates tiles by $90^\circ$ at every action; \texttt{MOVE\_FORWARD} follows the current direction. &
Dynamic state tracking, action timing,
and anticipating movement outcomes. \\

\bottomrule
\end{tabularx}
\end{table}

\subsection{Evaluation Maze Suite}
\label{sec:maze_suite}

We evaluate a diagnostic suite of 15 mazes, each defined
on an $18 \times 18$ grid with a dense corridor layout.
All mazes share a common substrate containing two
color-matched key-door pairs (red and blue) and one
switch-gate pair. The suite covers all $2^4-1=15$
non-empty combinations of four additional mechanisms:
portals, death tiles, frozen tiles, and rotating tiles.
These configurations comprise four mazes with one
additional mechanism type, six with two, four with
three, and one with all four.

Although the mazes share a common object-dependency
structure, the interactions required by an optimal
solution differ. In particular, portals can create
shortcuts that bypass portions of the key-door and
switch-gate chain. We therefore characterize each
maze using both its mechanism composition and the
interactions performed along a canonical shortest
executable trajectory.

\begin{table*}[!htbp]
\centering
\footnotesize
\caption{Maze configurations and shortest-path solutions.
All 15 mazes contain two key-door pairs (red and blue)
and one switch-gate pair (yellow). The first column lists the
additional mechanisms present in each maze.
For each configuration, we report the shortest
solution found by breadth-first search (BFS),
the number of states explored during search,
and the interactions performed along that solution.}

\label{tab:maze_suite}
\begin{tabularx}{\textwidth}{
    @{}p{0.23\textwidth}rr
    p{0.25\textwidth}X@{}
}
\toprule
\textbf{Additional mechanisms} &
\textbf{BFS actions} &
\textbf{States explored} &
\textbf{Dependency interactions} &
\textbf{Additional mechanism usage} \\
\midrule

\multicolumn{5}{@{}l}{
\textit{One additional mechanism}
} \\
Portals & 90 & 2,032 &
Red and blue doors & 2 portal jumps \\
Death & 121 & 1,498 &
Full chain & None \\
Rotating & 128 & 6,132 &
Full chain & 5 rotating-tile rides \\
Frozen & 131 & 1,716 &
Full chain & 2 freeze landings \\

\midrule
\multicolumn{5}{@{}l}{
\textit{Two additional mechanisms}
} \\
Portals + rotating & 49 & 1,881 &
None & 2 portal jumps; 2 rides \\
Portals + death & 77 & 1,712 &
Switch and blue door & 3 portal jumps \\
Death + rotating & 95 & 6,373 &
Full chain & 3 rides \\
Portals + frozen & 95 & 2,218 &
Switch and blue door &
3 portal jumps; 2 freezes \\
Frozen + rotating & 144 & 6,494 &
Full chain & 4 freezes; 4 rides \\
Death + frozen & 161 & 2,048 &
Full chain & 8 freezes \\

\midrule
\multicolumn{5}{@{}l}{
\textit{Three additional mechanisms}
} \\
Portals + death + rotating & 63 & 3,819 &
Switch only & 2 portal jumps; 2 rides \\
Portals + rotating + frozen & 75 & 4,888 &
Switch only &
2 portal jumps; 2 freezes; 2 rides \\
Portals + death + frozen & 81 & 1,499 &
Switch only &
2 portal jumps; 4 freezes \\
Death + rotating + frozen & 147 & 6,471 &
Full chain & 4 freezes; 4 rides \\

\midrule
\multicolumn{5}{@{}l}{
\textit{Four additional mechanisms}
} \\
All four & 75 & 7,428 &
Blue door only &
2 portal jumps; 1 freeze; 3 rides \\

\bottomrule
\end{tabularx}
\end{table*}

For each maze, we compute a shortest executable action
sequence using breadth-first search (BFS) over the
complete environment state. The search accounts for
agent orientation, inventory, mechanism states, and
dynamic transitions in addition to spatial position.

Across the suite, optimal trajectories range from
49 to 161 actions (mean 102.1), while BFS explores
between 1,498 and 7,428 states. These quantities
capture distinct aspects of task complexity:
optimal action count measures the length of the
shortest successful execution, whereas search-state
count reflects the computational effort of the
reference search procedure.

The distinction is particularly apparent in mazes
with dynamic mechanisms. The maze containing all
four additional mechanisms has a 75-action optimal
solution but requires 7,428 explored states. By
contrast, the maze combining death and frozen tiles
has the longest optimal trajectory at 161 actions,
yet requires only 2,048 explored states.

Mechanism presence also differs from mechanism
necessity. All seven mazes without portals follow
the complete key-door and switch-gate chain in
their canonical optimal solutions. In contrast,
each of the eight portal-containing mazes bypasses
at least one of these interactions. Thus, adding
mechanisms need not increase the length of an
optimal plan and may instead introduce alternative
solutions.

\subsection{Observation Interfaces}
\label{sec:observation_interfaces}

\begin{figure*}[!htbp]
    \centering
    \includegraphics[width=\textwidth]
        {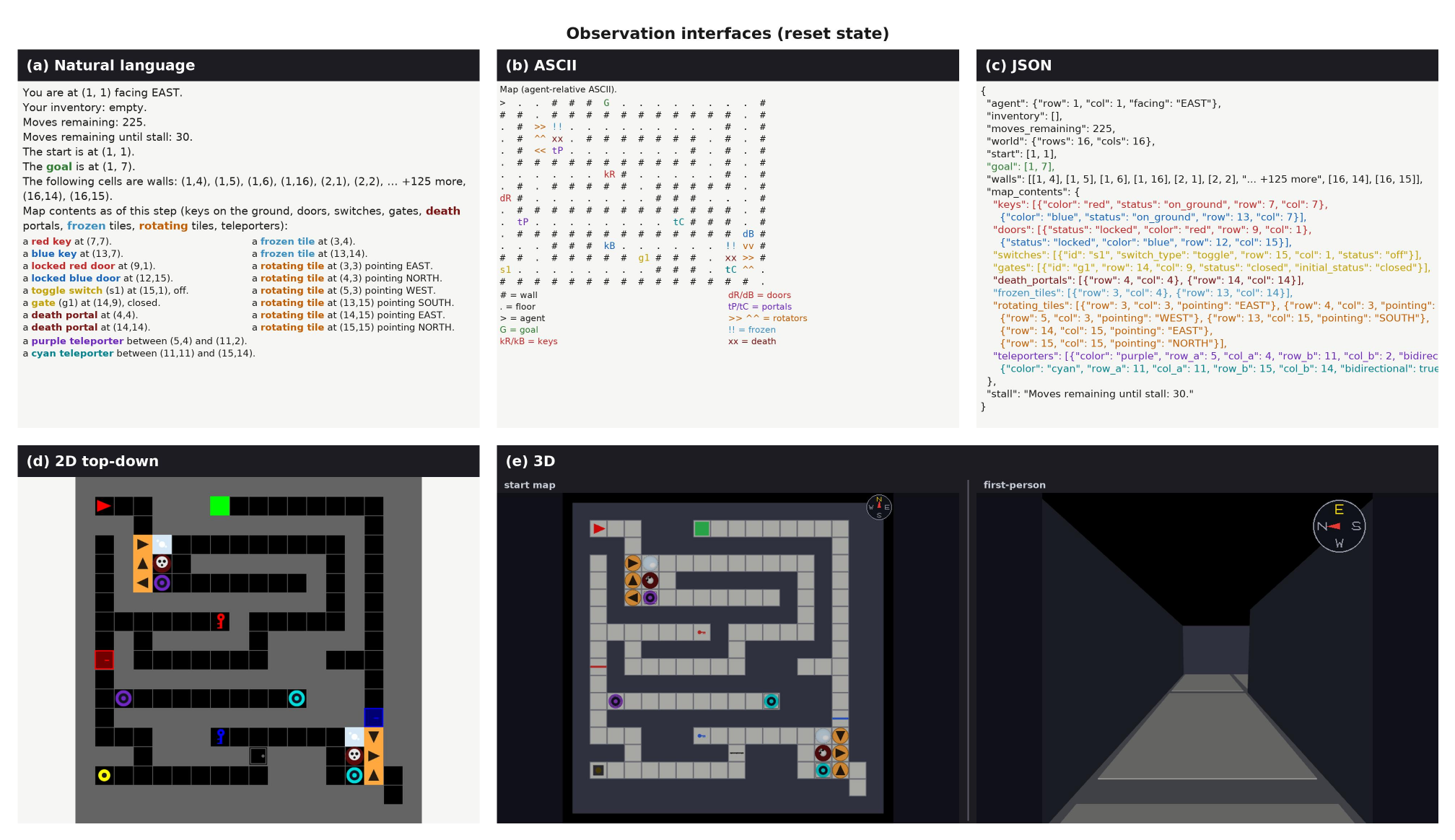}
    \caption{Five observation interfaces for the same
    underlying maze and agent state: (a) natural language,
    (b) ASCII, (c) JSON, (d) 2D top-down image, and
    (e) 3D egocentric image with an initial global map.
    The panels illustrate differences in spatial
    representation and information presentation while
    holding the environment and task fixed.}
    \label{fig:observation_interfaces}
\end{figure*}

We evaluate each maze through five observation interfaces:
three text-based representations (natural language, ASCII,
and JSON) and two visual representations (2D top-down and
3D egocentric views). All five interfaces share the same
underlying maze layouts, transition dynamics, task
objectives, and egocentric action space. They differ in how
spatial structure, object locations, and evolving
environment states are presented to the agent.
Figure~\ref{fig:observation_interfaces} illustrates the
five representations of the same maze.

\paragraph{Text-based interfaces.}
The three textual interfaces provide explicit symbolic
descriptions of the environment but differ in their
organization and presentation.

\begin{itemize}
    \item \textbf{Natural language (NL):} The maze is
    described using coordinate-based text, including
    its dimensions, wall locations, start and goal
    positions, and the locations and states of
    interactive objects. Subsequent observations report
    the agent's current state and updated mechanism
    information.

    \item \textbf{ASCII:} The maze is represented as a
    two-dimensional grid of character tokens. Walls,
    traversable cells, objects, and the agent's position
    are encoded using distinct symbols, accompanied by
    a legend. The grid is updated after each action to
    reflect changes in the environment.

    \item \textbf{JSON:} The environment is represented
    using structured fields describing the grid,
    objects, their coordinates, and their states.
    Subsequent observations provide updated agent and
    mechanism states in the same structured format.
\end{itemize}

\paragraph{Visual interfaces.}
The visual interfaces require agents to interpret
rendered observations rather than receiving an explicit
symbolic description of the maze.

\begin{itemize}
    \item \textbf{2D top-down:} Each observation contains
    an image of the complete maze from an overhead
    perspective. The agent, walls, goal, and mechanisms
    are represented by colored objects and symbols.
    The image is updated after each action, allowing
    the agent to observe changes in object and
    mechanism states.

    \item \textbf{3D egocentric:} The agent receives
    a rendered egocentric view aligned with its
    position and orientation. Unlike the 2D interface,
    the current image provides a local perspective
    rather than a complete overhead view. To provide
    initial global spatial context, the agent is also
    supplied with a fixed top-down map of the maze's
    initial state. This map is not updated as the
    episode progresses; subsequent environment changes
    must be interpreted through the egocentric
    observations.
\end{itemize}

The interfaces therefore differ not only in modality,
but also in their presentation of spatial and state
information. Text-based interfaces explicitly encode
object coordinates and mechanism states, whereas visual
interfaces require these properties to be inferred from
rendered observations. Furthermore, the 2D interface
provides a continuously updated global view, while the
3D interface combines an initial global map with
egocentric observations of the evolving environment.

\subsection{Evaluation Protocol}
\label{sec:evaluation_protocol}

\paragraph{Models and evaluation setup.}
We evaluate three frontier models: Claude Opus 5.5,
GPT-6 Astra, and Kimi K3. Each model is evaluated on
all 15 mazes through each of the five observation
interfaces, yielding $3 \times 15 \times 5 = 225$
episodes. We conduct one evaluation episode per
model-maze-interface combination, with no
task-specific fine-tuning or demonstrations.

All models are evaluated with extended reasoning
enabled. Claude Opus 5.5 and GPT-6 Astra use the
\texttt{xhigh} reasoning-effort setting, while Kimi K3
uses \texttt{max}. Each model is configured with a
maximum output budget of 64,000 tokens per response.
This is a per-query limit rather than a fixed reasoning
budget for the entire episode.

\paragraph{Prompting and interaction.}
We use a minimal, zero-shot prompting protocol across
all interfaces. Agents are instructed to reach the goal
and are provided with the available action space, but
are not explicitly given the rules governing individual
mechanisms. Each model selects one action at a time
based on its current observation and interaction
history. The environment executes the action and
returns an updated observation before the next
decision.

The evaluation uses full interaction history, subject
to a context-length limit. Previous observations,
selected actions, and available execution feedback
are included in subsequent requests. Each model query
is constructed independently rather than relying on
persistent API conversation state. Thus, agents can
reason over earlier interactions within an episode,
but do not retain information across separate maze
episodes.

\paragraph{Episode termination.}
An episode ends successfully when the agent reaches
the goal. Otherwise, execution is bounded by two
termination criteria:
\begin{itemize}
    \item Step Cap: Each maze has an action budget proportional
to the length of its BFS-optimal solution. For maze
$m$, the maximum number of executable actions is $B_m = 3L_m^*$
where $L_m^*$ is the minimum number of actions
required to solve the maze. This provides longer
action budgets for mazes with longer optimal plans
while maintaining a common budget multiplier.
All executed actions count toward this limit,
including ineffective actions and those preceding
a death-tile reset.
\item Stall: A progress-stall watchdog terminates an
episode after 30 consecutive actions without
reaching a previously unseen progress state.
Progress states are defined using the agent's
position, inventory, collected keys, door and gate
states, switch states, and other persistent
environment changes. Changes in orientation alone
do not constitute progress. Thus, repeatedly
traversing previously visited states without
altering the environment can trigger termination
even when the agent continues to move.

\end{itemize}

\paragraph{Evaluation metrics.}
We assess performance along four dimensions:

\begin{itemize}
    \item \textbf{Task completion:} The number and
    proportion of mazes successfully solved under each
    model-interface configuration.

    \item \textbf{Action efficiency:} For successful
    episodes, we measure the ratio of executed actions
    to the BFS-optimal action count $\rho_{i,m} = \frac{L_{i,m}}{L_m^*}$
    where $L_{i,m}$ is the number of actions taken
    by model-interface configuration $i$ on maze $m$.
    A ratio of $1$ indicates optimal execution, while
    larger values indicate additional actions. We
    also examine the absolute excess action count,
    $L_{i,m}-L_m^*$.

    \item \textbf{Interaction behavior:} We analyze
    recorded trajectories to identify mechanism
    interactions, unsuccessful actions, repeated
    states, and termination causes. These diagnostics
    help distinguish failures in navigation,
    mechanism operation, and plan execution.

    \item \textbf{Reasoning expenditure and cost:}
    We record model output and reasoning-token usage,
    where available, together with estimated API
    expenditure. These measurements characterize
    computational expenditure relative to task
    completion and trajectory efficiency.
\end{itemize}

\section{Results}
\label{sec:results}

\subsection{Representation-Dependent Performance}
\label{sec:representation_performance}

We examine how model performance varies across five
observation interfaces while holding the underlying maze
tasks fixed. We first compare task completion and execution
efficiency across representations, then examine how these
differences vary across individual models and mazes.

\subsubsection{Performance Across Observation Interfaces}
\label{sec:interface_performance}

\begin{table*}[!htbp]
\centering
\small
\setlength{\tabcolsep}{5pt}

\caption{Performance across 15 mazes, three models,
and five observation interfaces. Action efficiency
and excess actions are calculated over successful
episodes only. Near-stall denotes a successful
episode that came within 10 actions of triggering
the stall watchdog.}
\label{tab:r2_scoreboard}
\begin{tabular}{@{}llrrrrrrrr@{}}
\toprule
\textbf{Interface} &
\textbf{Model} &
\textbf{Solved} &
\shortstack{\textbf{Mean}\\\textbf{solve}} &
\shortstack{\textbf{Mean}\\\textbf{stall}} &
\shortstack{\textbf{Mean}\\\textbf{BFS}} &
\shortstack{\textbf{Actions}\\\textbf{/ BFS}} &
\shortstack{\textbf{Excess}\\\textbf{actions}} &
\shortstack{\textbf{Stall}\\\textbf{/ cap}} &
\shortstack{\textbf{Near-stall}\\\textbf{solves}} \\
\midrule

JSON
& Opus 5.5 & 15/15 & 107.9 & - & 102.1 & 1.06 & 86 & 0/0 & 0/15 \\
& Astra & 15/15 & 105.1 & - & 102.1 & 1.03 & 44 & 0/0 & 0/15 \\
& Kimi K3 & 15/15 & 111.1 & - & 102.1 & 1.09 & 135 & 0/0 & 0/15 \\

\midrule
ASCII
& Opus 5.5 & 15/15 & 110.5 & - & 102.1 & 1.08 & 126 & 0/0 & 0/15 \\
& Astra & 15/15 & 114.0 & - & 102.1 & 1.12 & 178 & 0/0 & 0/15 \\
& Kimi K3 & 14/15 & 112.6 & 117.0 & 103.6 & 1.09 & 125 & 1/0 & 1/14 \\

\midrule
Coordinates
& Opus 5.5 & 15/15 & 111.3 & - & 102.1 & 1.09 & 138 & 0/0 & 0/15 \\
& Astra & 15/15 & 116.7 & - & 102.1 & 1.14 & 219 & 0/0 & 1/15 \\
& Kimi K3 & 13/15 & 126.6 & 90.0 & 106.3 & 1.19 & 264 & 2/0 & 1/13 \\

\midrule
2D top-down
& Opus 5.5 & 11/15 & 155.3 & 117.0 & 96.9 & 1.60 & 642 & 4/0 & 0/11 \\
& Astra & 12/15 & 134.4 & 88.0 & 95.8 & 1.40 & 464 & 3/0 & 2/12 \\
& Kimi K3 & 0/15 & - & 101.6 & - & - & - & 14/1 & - \\

\midrule
3D + map
& Opus 5.5 & 15/15 & 147.1 & - & 102.1 & 1.44 & 675 & 0/0 & 10/15 \\
& Astra & 15/15 & 112.5 & - & 102.1 & 1.10 & 155 & 0/0 & 0/15 \\
& Kimi K3 & 0/15 & - & 69.3 & - & - & - & 15/0 & - \\

\bottomrule
\end{tabular}

\end{table*}

Table~\ref{tab:r2_scoreboard} reports task completion
and execution efficiency across the five observation
interfaces. Performance is consistently high under
text representations: Opus and Astra solve all 45
episodes each, while Kimi solves 42/45. All three
models achieve 15/15 solves under JSON, with Kimi's
three failures occurring under ASCII (one) and
coordinates (two). Successful trajectories are
generally close to the BFS optimum, with pooled
action ratios between 1.03 and 1.19. However, the
choice of textual encoding still affects efficiency.
For instance, Astra requires 1.03 times the optimal
actions under JSON but 1.14 times under coordinates,
despite solving every maze in both settings.

Performance changes considerably under visual
observations. In the 2D top-down condition, Opus
solves 11/15 mazes and Astra 12/15, while Kimi
solves none. The successful trajectories are also
longer: Opus and Astra require 1.60 and 1.40 times
the BFS optimum, respectively. Kimi terminates
through the stall watchdog on 14 mazes and reaches
the action cap on the remaining one. These differences
arise on the same mazes that the models solve almost
entirely under textual representations.

With 3D egocentric observations and an initial top-down
map, Opus and Astra return to 15/15 solves, while
Kimi continues to solve none. Astra also improves
substantially in efficiency, requiring only 1.10
times the BFS-optimal actions, compared with 1.44
for Opus. Notably, both models achieve higher
completion rates in 3D despite receiving a continuously
updated global view in 2D. The comparison is not
strictly one of spatial perspective, since the
interfaces also differ in how environmental information
is presented. Nevertheless, it shows that access
to a complete overhead view does not, by itself,
ensure better performance.

\subsubsection{Model and Maze-Specific Variation}
\label{sec:maze_variation}

\begin{figure*}[!htbp]
    \centering
    \includegraphics[width=\textwidth]
        {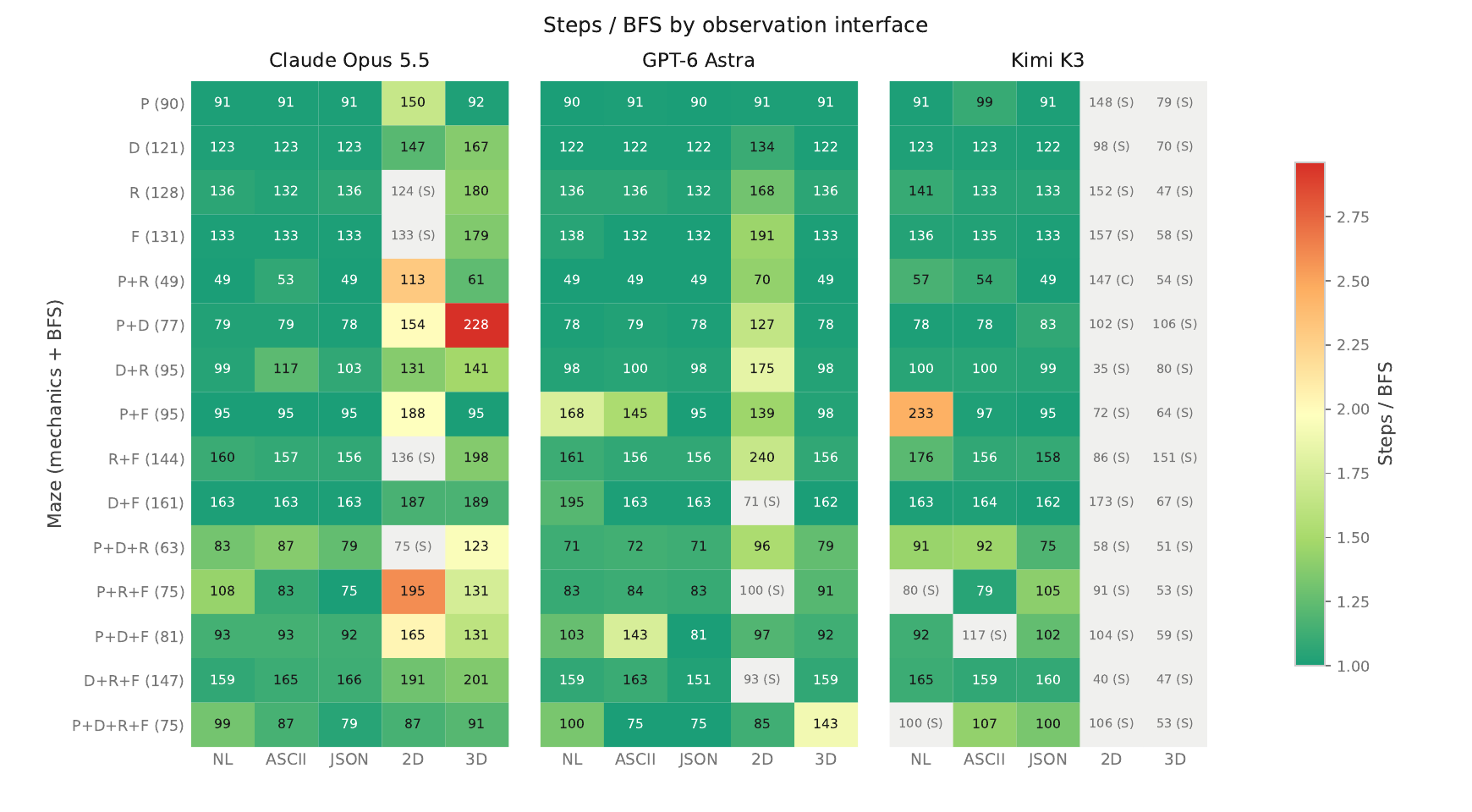}
    \caption{
    Maze-level task completion and execution efficiency
    across three models and five observation interfaces.
    Each row represents one maze, ordered by its
    BFS-optimal action count (shown in parentheses).
    Columns are grouped by model and observation
    interface. Cells report the number of executed
    actions, with successful episodes colored by their
    ratio to the BFS-optimal action count (darker
    colors indicate greater efficiency).
    Unsuccessful episodes are unshaded and marked
    S (stall) or C (step cap), alongside their executed
    action counts. Maze labels indicate additional
    mechanisms: P = portals, D = death, R = rotating,
    and F = frozen.
    }
    \label{fig:maze_performance}
\end{figure*}

Figure~\ref{fig:maze_performance} reports
maze-level outcomes and executed actions across
models and observation interfaces. Even among
textual representations, performance on individual
mazes can differ considerably. On the
portals-frozen maze (BFS: 95 actions), all three
models finish in 95 actions under JSON, whereas
Astra and Kimi require 168 and 233 actions under
coordinates, respectively. Kimi also fails on
few mazes under ASCII and coordinates,
despite solving all under JSON.

Differences between the visual interfaces are
similarly inconsistent across models and mazes.
On the portals-death maze (BFS: 77), Astra
improves from 127 actions in 2D to 78 in 3D,
while Opus increases from 154 to 228. On the
portals-frozen maze, both improve: Opus from
188 to 95 actions and Astra from 139 to 98.
These examples show that the aggregate 2D-to-3D
improvement is not uniform across individual
environments. We examine the underlying
navigation, mechanism-interaction, and planning
behaviors in Section~\ref{sec:trajectory_analysis}.

\subsection{Trajectory-Level Analysis}
\label{sec:trajectory_analysis}

\subsubsection{Navigation and Mechanism Failures}
\label{sec:mechanism_failures}

\begin{figure*}[!htbp]
    \centering
    \includegraphics[width=\textwidth]
        {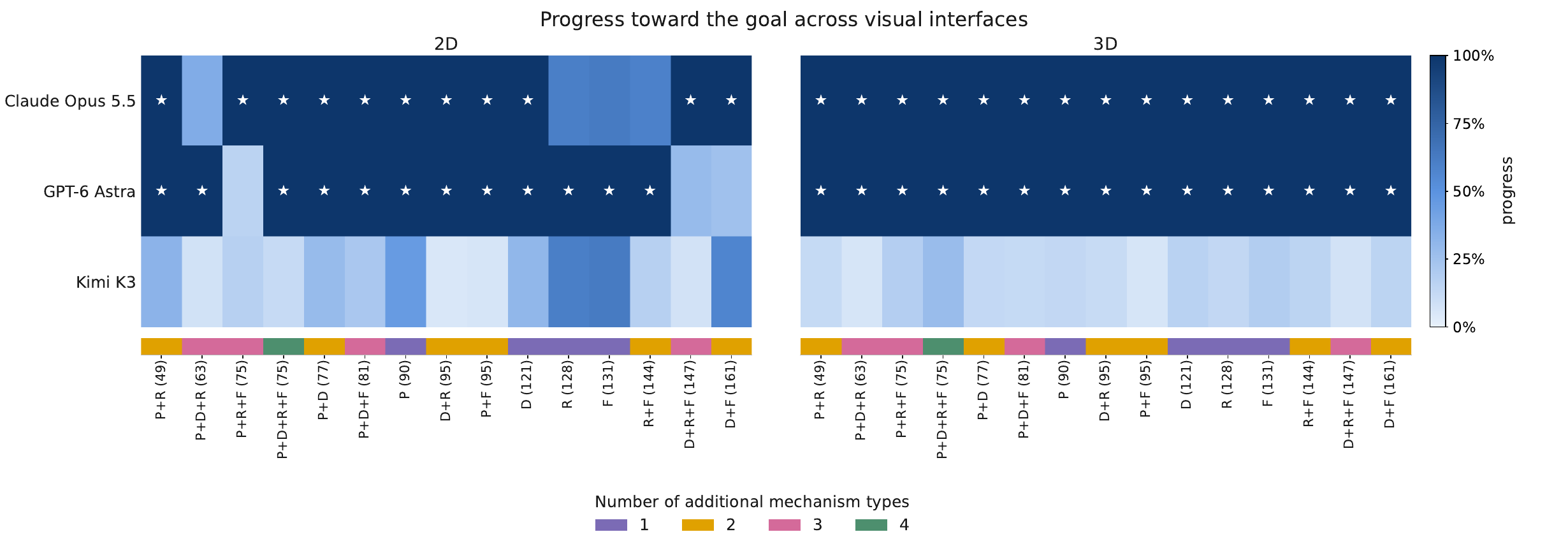}

\caption{Progress toward the goal under 2D and 3D
observations. Each cell represents one model--maze
episode, colored by normalized progress
$1-d_{\min}/L^*$, where $L^*$ is the BFS-optimal
solution length and $d_{\min}$ is the minimum
remaining BFS distance to the goal encountered
during the episode. Stars indicate successful
completion. Mazes are annotated by the number of
additional mechanism types.}
    \label{fig:progress_grid}
\end{figure*}

Figure~\ref{fig:progress_grid} summarizes progress
toward the goal under visual observations. While
Opus and Astra complete most 2D episodes and all
3D episodes, Kimi fails to complete any visual
maze. Nevertheless, Kimi makes partial progress
in several 2D episodes, whereas its progress in
3D is generally more limited.

The trajectory logs provide further insight into
these outcomes. In 2D, Opus reaches the switch
in all four failed episodes but does not activate
it, while Astra's three failures occur earlier
during navigation. Kimi acquires the red key and
opens the red door on five mazes but fails to
complete any of them. In 3D, Kimi never
successfully picks up a key, opens a door, or
activates a switch.

\begin{figure*}[!htbp]
    \centering
    \includegraphics[width=\textwidth]
        {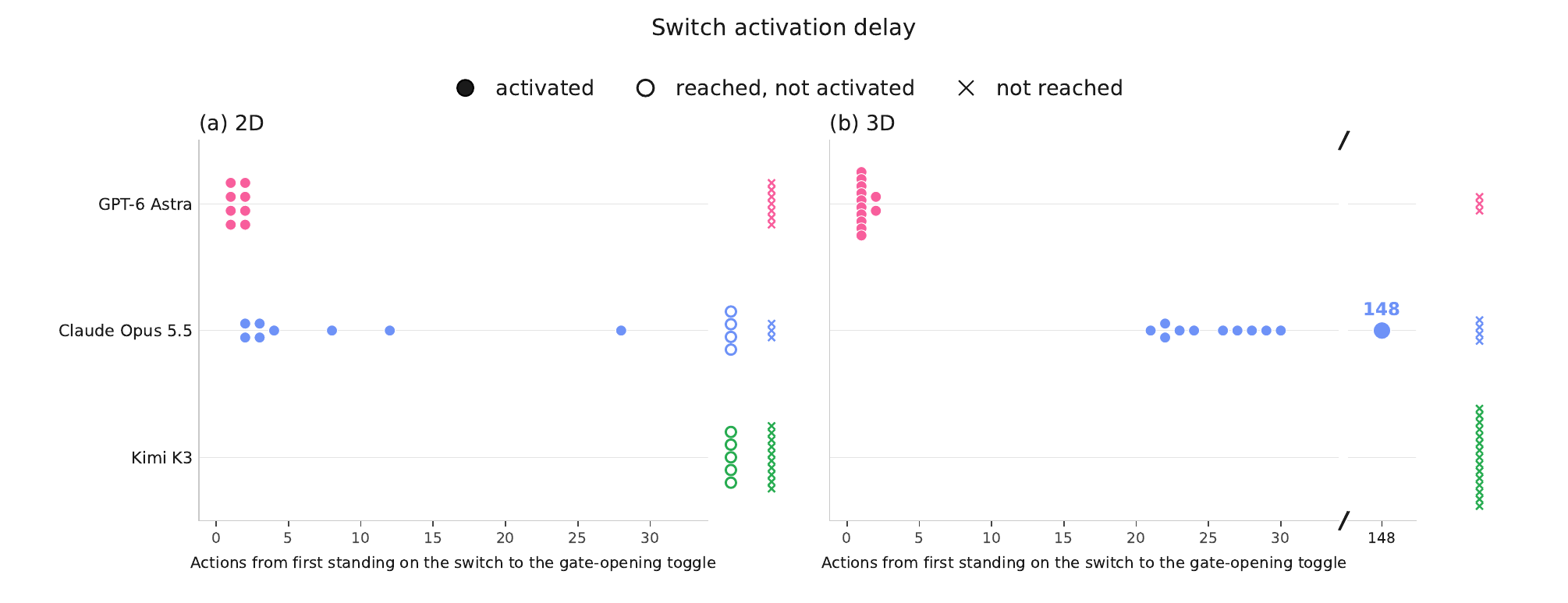}
    \caption{
Switch activation delay under (a) 2D and
(b) 3D observations. Filled circles indicate
successful switch activations, positioned by
the number of actions between first reaching
the switch and activating it. Hollow circles
indicate episodes where the switch was reached
but never activated; crosses indicate episodes
where the switch was not reached. The 148-action delay for Opus in 3D is shown using a broken axis.
    }
    \label{fig:switch_delay}
\end{figure*}

Switch activation is particularly problematic for
Opus (Figure~\ref{fig:switch_delay}). In 2D, its
eight successful activations take 2-28 actions
after first reaching the switch. It also attempts
to toggle the closed gate directly 39 times.
In 3D, Opus initially leaves the switch without
activating it on all 11 routes that use it, and
returns to the closed gate on 10. The longest
activation delay is 148 actions. Astra, by
comparison, activates the switch within one or
two actions of reaching it in both interfaces.
Kimi never successfully activates a switch in
2D and never reaches one in 3D.

\begin{figure*}[!htbp]
    \centering
    \includegraphics[width=\textwidth]
        {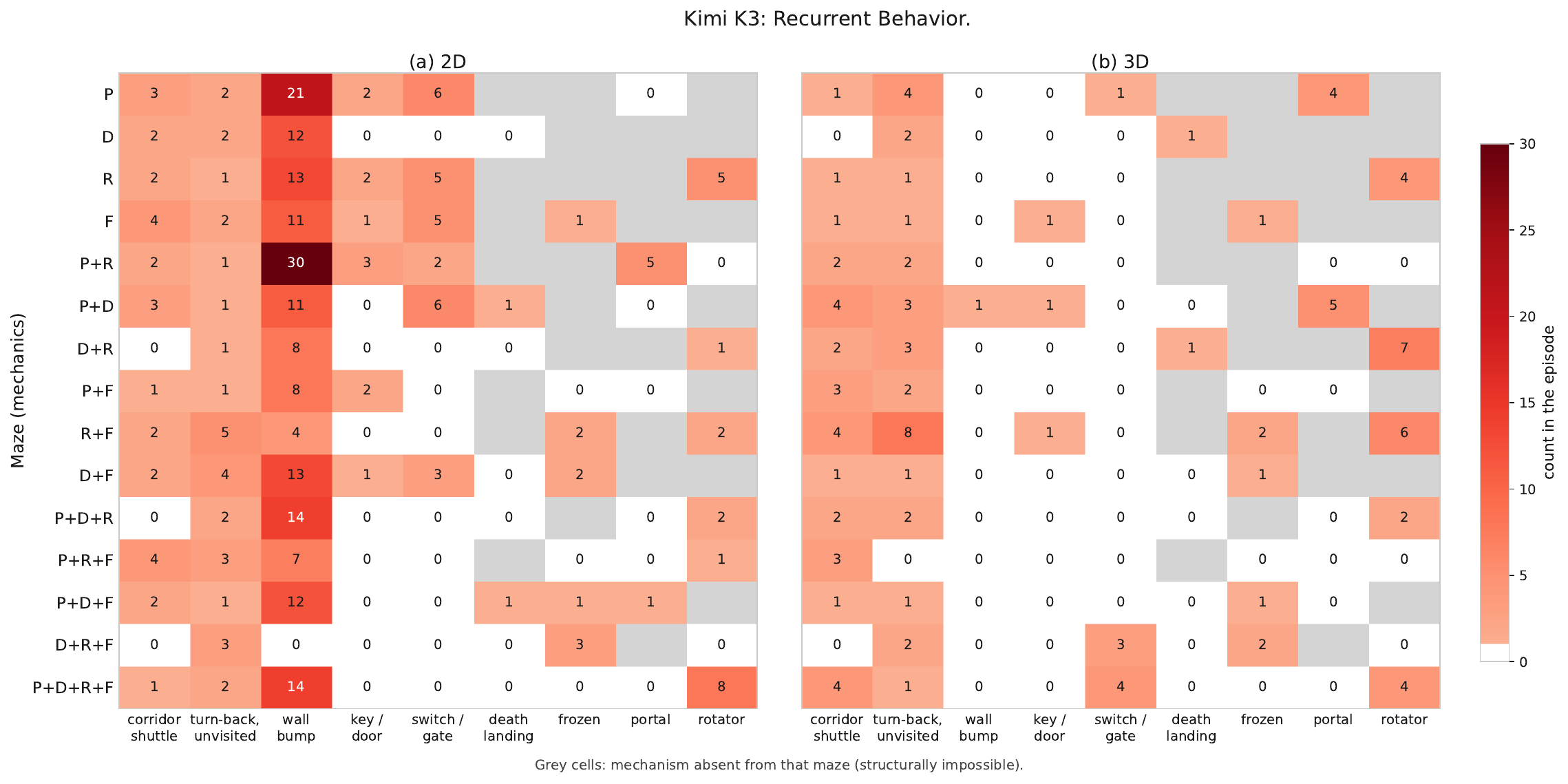}
    \caption{
    Navigation patterns and mechanism-related events in Kimi's unsuccessful trajectories under
    (a) 2D and (b) 3D observations. Rows represent
    the 15 mazes and columns the recorded behavioral
    categories. Cell annotations report occurrence
    counts over the full episode. Gray cells indicate
    mechanisms absent from the maze, while white cells
    indicate zero recorded occurrences. 
    }
    \label{fig:kimi_loops}
\end{figure*}

Kimi also exhibits frequent repetitive movement
(Figure~\ref{fig:kimi_loops}). Its 2D trajectories
contain 178 blocked forward moves into walls,
along with repeated corridor traversal, portal
loops, and two death-tile resets. In 3D, recurrent
movement takes the form of corridor shuttles,
reversals, and repeated encounters with rotating
and frozen tiles. These behaviors often occur
after an earlier navigation or interaction error,
rather than being the initial cause of failure.

\subsubsection{Planning Efficiency and Robustness}
\label{sec:planning_efficiency}

Successful trajectories can differ substantially in
execution length. In 3D, Opus and Astra both solve
all 15 mazes, but accumulate 675 and 155 actions
beyond BFS, respectively. Of Opus's excess actions,
411 (61\%) occur during the switch-gate phase,
consistent with the delayed activations discussed
in Section~\ref{sec:mechanism_failures}. Astra's
additional actions are more distributed across
navigation and dynamic mechanisms.

\begin{figure*}[!htbp]
    \centering
    \includegraphics[width=\textwidth]
        {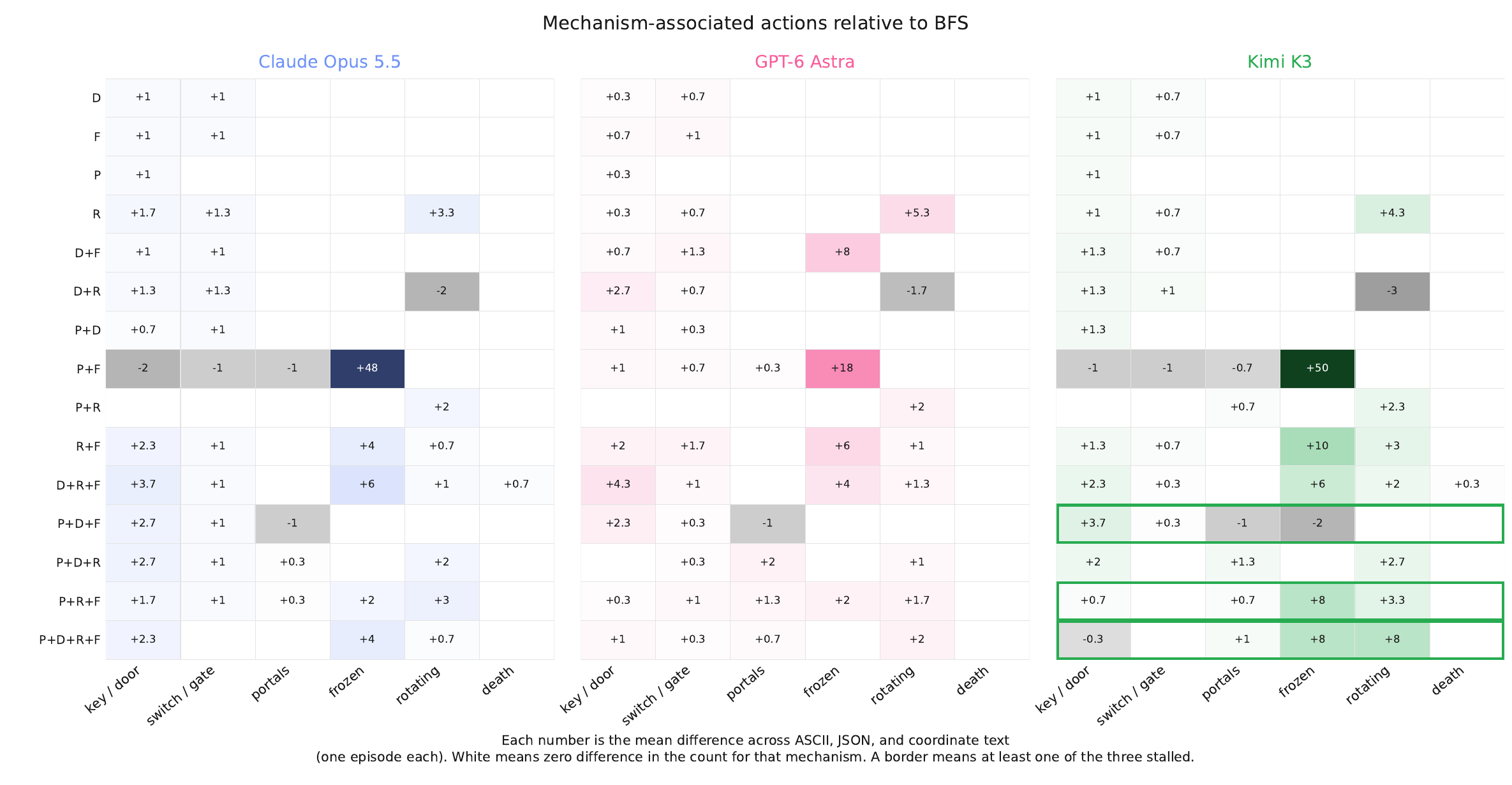}

\caption{Mean difference in mechanism-associated
actions relative to the BFS reference across
ASCII, JSON, and coordinate-based observations.
Each cell averages three episodes, one per
textual interface. Positive values indicate
additional mechanism-associated actions;
negative values indicate fewer actions than
the reference. White cells indicate zero
difference. Outlined rows denote configurations
with at least one unsuccessful episode, for
which the differences may reflect incomplete
execution. Mechanism-level differences need
not sum to total excess actions.}
    \label{fig:mechanism_efficiency}
\end{figure*}

Figure~\ref{fig:mechanism_efficiency} compares
mechanism-associated actions against the BFS
reference, averaged across the three textual
interfaces. Most differences are relatively
small, but some trajectories exhibit substantial
additional exposure to dynamic mechanisms.
On the portals-frozen maze, models accumulate
18-50 additional frozen-associated actions on
average, despite the availability of shorter
routes. The figure also shows differences in
key-door and switch-gate interactions,
indicating that models sometimes follow
longer dependency sequences than those used by
the BFS reference. These differences reflect variations in route choice and action efficiency, rather than necessarily indicating failures to operate the mechanisms.

Table~\ref{tab:robustness} evaluates the sensitivity
of recorded trajectories to stricter termination
criteria. Textual performance remains relatively
stable under tighter action caps, although reducing
the stall threshold to 10 affects all three models.
The visual trajectories are considerably more
sensitive. In 3D, reducing the stall threshold from
30 to 20 retains only 5/15 Opus solves, compared
with 15/15 for Astra. Under a 1.5$\times$ BFS
action cap, the corresponding counts are 11/15
and 14/15. In 2D, a 10-action stall threshold
reduces Opus and Astra to 2/15 and 3/15 solves,
respectively. These results are obtained by
reapplying the stopping criteria to recorded
trajectories, without additional model runs.

\begin{table*}[!htbp]
\centering
\small
\setlength{\tabcolsep}{6pt}
\renewcommand{\arraystretch}{1.08}
\caption{Successful episodes retained under stricter
termination criteria. Each entry reports the number
of successful episodes out of 15. Alternative action
caps and stall thresholds are applied independently
to the recorded trajectories.}
\label{tab:robustness}

\begin{tabular}{@{}llccccc@{}}
\toprule
\textbf{Interface} &
\textbf{Model} &
\textbf{Original} &
\shortstack{\textbf{Cap}\\\textbf{2$\times$ BFS}} &
\shortstack{\textbf{Cap}\\\textbf{1.5$\times$ BFS}} &
\shortstack{\textbf{Stall}\\\textbf{20}} &
\shortstack{\textbf{Stall}\\\textbf{10}} \\
\midrule

JSON
& Opus 5.5 & 15 & 15 & 15 & 15 & 13 \\
& Astra & 15 & 15 & 15 & 15 & 14 \\
& Kimi K3 & 15 & 15 & 15 & 15 & 11 \\

\midrule
ASCII
& Opus 5.5 & 15 & 15 & 15 & 15 & 12 \\
& Astra & 15 & 15 & 13 & 15 & 12 \\
& Kimi K3 & 14 & 14 & 14 & 13 & 11 \\

\midrule
Coordinates
& Opus 5.5 & 15 & 15 & 15 & 15 & 14 \\
& Astra & 15 & 15 & 14 & 14 & 10 \\
& Kimi K3 & 13 & 12 & 12 & 12 & 9 \\

\midrule
2D
& Opus 5.5 & 11 & 8 & 5 & 11 & 2 \\
& Astra & 12 & 12 & 8 & 10 & 3 \\
& Kimi K3 & 0 & 0 & 0 & 0 & 0 \\

\midrule
3D + map
& Opus 5.5 & 15 & 14 & 11 & 5 & 3 \\
& Astra & 15 & 15 & 14 & 15 & 12 \\
& Kimi K3 & 0 & 0 & 0 & 0 & 0 \\

\bottomrule
\end{tabular}
\end{table*}

\subsubsection{Representative Trajectory Case Studies}
\label{sec:trajectory_cases}

\begin{figure*}[!htbp]
    \centering

    \begin{minipage}[!htbp]{0.48\textwidth}
        \centering
        \includegraphics[width=\linewidth]
            {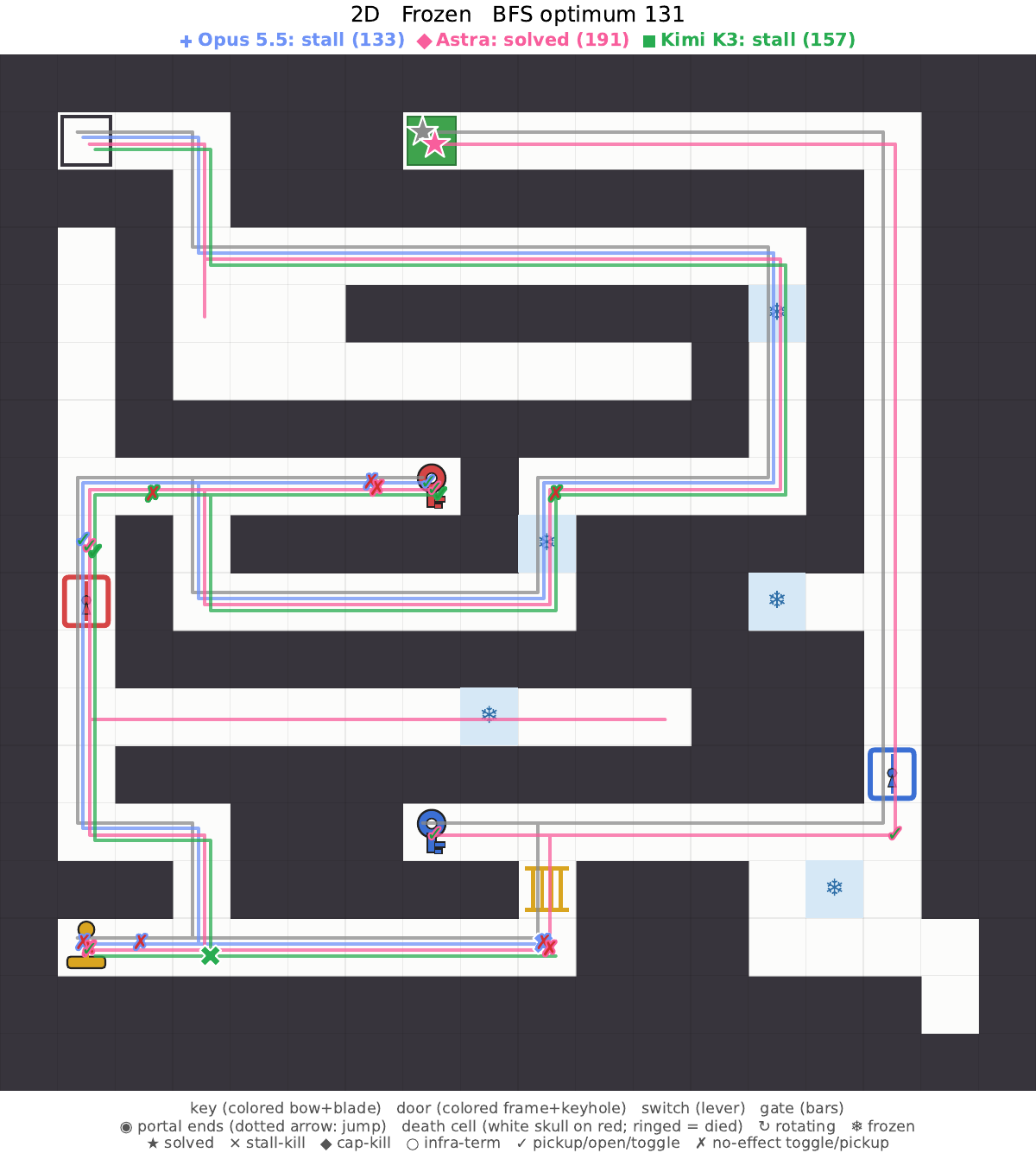}
        
        \small (a) 2D: Switch interaction failure
    \end{minipage}
    \hfill
    \begin{minipage}[!htbp]{0.48\textwidth}
        \centering
        \includegraphics[width=\linewidth]
            {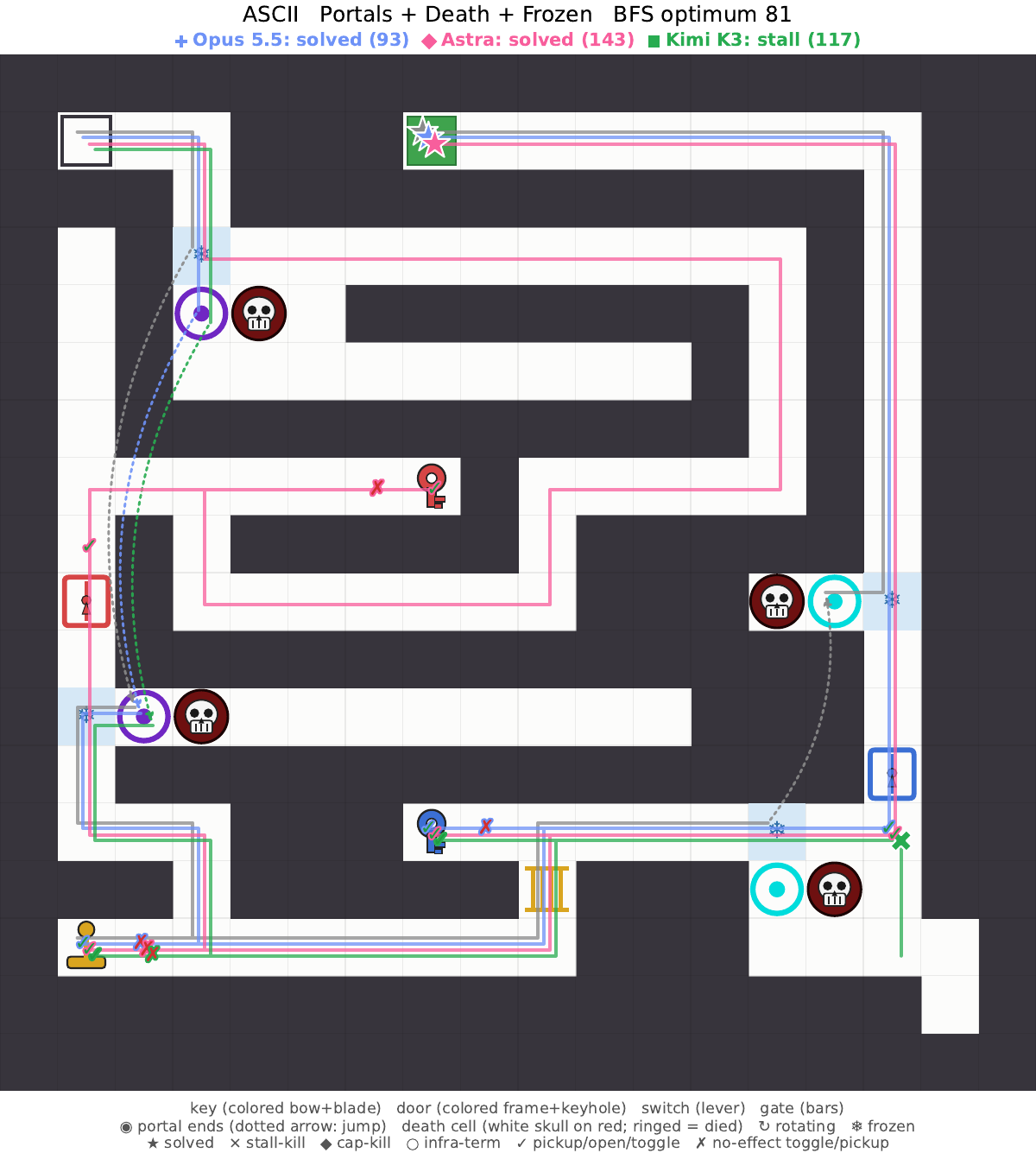}

        \small (b) ASCII: Unnecessary dependencies
    \end{minipage}

    \caption{
    Representative trajectories compared with BFS-optimal
    paths. (a) Under 2D observations on the frozen-tile
    maze, Opus and Kimi fail to activate the switch,
    whereas Astra completes the maze.
    (b) Under ASCII observations on the
    portals-death-frozen maze, Astra follows
    unnecessary key-door dependencies, resulting
    in a substantially longer trajectory.
    Gray paths indicate BFS references; blue,
    pink, and green correspond to Opus, Astra,
    and Kimi, respectively.
    }
    \label{fig:trajectory_cases}
\end{figure*}

Figure~\ref{fig:trajectory_cases} shows two
representative mazes, comparing model trajectories
with their BFS-optimal reference paths.

\textbf{Unnecessary dependencies (ASCII).}
On the portals-death-frozen maze, the shortest
solution requires 81 actions and bypasses both
key-door interactions. Opus additionally opens
the blue door and finishes in 93 actions, while
Astra completes both key-door interactions and
takes 143 actions. Kimi activates the switch and
acquires the blue key but stalls after 117 actions
without opening the blue door. The difference
between Opus and Astra arises primarily from
route selection rather than difficulty operating
the mechanisms.

\textbf{Switch interaction failures (2D).}
On the frozen-tile maze (BFS: 131), all three
models acquire the red key and open the red door.
Opus reaches the switch at action 103 but steps
off and attempts to toggle it from an adjacent
cell, eventually stalling at 133 actions. Kimi
reaches the switch at action 116 but issues DONE
instead of activating it, stalling at 157.
Astra successfully toggles the switch and
completes the maze in 191 actions.

\subsection{Reasoning Expenditure and Computational Cost}
\label{sec:reasoning_cost}

Table~\ref{tab:reasoning_cost} summarizes output-token
usage and evaluation cost across the five interfaces.
Models differ substantially in resource expenditure
even when their performance is similar. In 3D,
Opus and Astra both solve all 15 mazes, but generate
12.76M and 0.61M output tokens, respectively.
Kimi produces 12.49M tokens without solving any maze.
The corresponding evaluation costs are \$189.75,
\$51.97, and \$196.15.

Similar differences appear across the textual
interfaces, where Astra consistently uses fewer
output tokens than Opus and Kimi while achieving
comparable or better task completion. Greater token
expenditure therefore does not consistently correspond
to better execution. These comparisons reflect
observed resource usage rather than equivalent
computational effort, since token accounting,
and pricing differ across providers.

\begin{table*}[!htbp]
\centering
\small
\setlength{\tabcolsep}{6pt}
\renewcommand{\arraystretch}{1.1}

\caption{Output-token usage and evaluation cost across
the five observation interfaces. Each model-interface
configuration includes 15 episodes.}
\label{tab:reasoning_cost}

\begin{tabular}{@{}lrrrrrrrrr@{}}
\toprule
& \multicolumn{3}{c}{\textbf{Opus 5.5}}
& \multicolumn{3}{c}{\textbf{Astra}}
& \multicolumn{3}{c}{\textbf{Kimi K3}} \\
\cmidrule(lr){2-4}
\cmidrule(lr){5-7}
\cmidrule(l){8-10}

\textbf{Interface}
& \shortstack{Output\\(M)}
& \shortstack{Tokens\\/step}
& \shortstack{Cost\\(\$)}
& \shortstack{Output\\(M)}
& \shortstack{Tokens\\/step}
& \shortstack{Cost\\(\$)}
& \shortstack{Output\\(M)}
& \shortstack{Tokens\\/step}
& \shortstack{Cost\\(\$)} \\
\midrule

JSON
& 2.71 & 1,677 & 78.97
& 0.19 & 121 & 40.40
& 14.00 & 8,400 & 238.10 \\

ASCII
& 2.09 & 1,260 & 69.73
& 0.20 & 119 & 55.63
& 16.96 & 10,016 & 292.74 \\

Coordinates
& 3.03 & 1,816 & 33.11
& 0.34 & 193 & 13.93
& 17.83 & 9,764 & 273.50 \\

2D
& 6.65 & 3,259 & 100.13
& 1.22 & 677 & 80.12
& 19.57 & 12,438 & 311.26 \\

3D + map
& 12.76 & 5,592 & 189.75
& 0.61 & 377 & 51.97
& 12.49 & 12,145 & 196.15 \\

\bottomrule
\end{tabular}
\end{table*}

\section{Discussion and Limitations}
\label{sec:discussion}

\subsection{Implications for Generalizable Interactive Agents}
\label{sec:discussion_implications}

\paragraph{Interactive competence depends on observation representation.}
Model performance varies substantially across observation
interfaces despite identical underlying maze tasks and
transition dynamics. Agents that solve nearly all tasks
under structured textual observations can struggle when
the same information must be interpreted visually.
Moreover, performance does not improve monotonically
with access to global spatial information: Opus and
Astra achieve higher completion rates under 3D
egocentric observations with an initial map than under
continuously updated 2D top-down observations.
These results suggest that interactive competence
depends not only on the underlying reasoning task,
but also on how environmental information is presented
and interpreted.

\paragraph{Reaching a subgoal does not guarantee successful interaction.}
Trajectory analysis reveals a distinction between
navigating to a relevant object and correctly operating
it. Agents sometimes reach switches but fail to
activate them, repeatedly attempt ineffective actions,
or return to previously encountered gates without
resolving the underlying dependency. These behaviors
illustrate that successful interactive execution
requires more than spatial navigation: agents must
identify action affordances, maintain mechanism states,
and execute appropriate interactions at the correct
locations.

\paragraph{Long-horizon execution introduces additional failure modes.}
Even when agents identify relevant mechanisms,
they may repeatedly traverse familiar regions,
enter navigation loops, or follow unnecessary
dependency chains despite the availability of
shorter routes. Such behavior reflects difficulties
in maintaining and updating plans as the environment
evolves. These challenges may become increasingly
consequential in longer-horizon environments, where
local mistakes can accumulate, consume action budgets,
or prevent subsequent subgoals from being reached.

\paragraph{Task completion alone obscures important differences.}
Models with identical completion rates can differ
substantially in action efficiency, robustness to
termination criteria, and resource expenditure.
For example, Opus and Astra both solve all 15 mazes
under 3D observations, but Opus accumulates considerably
more excess actions and is more sensitive to stricter
stall thresholds. Evaluating interactive agents
therefore requires examining how tasks are completed,
rather than treating successful termination as
sufficient evidence of reliable execution.

Taken together, these findings motivate evaluations
that examine shared reasoning challenges across
different observation protocols. Although this work
does not directly test transfer between distinct task
domains, extending such evaluations to broader
interactive environments could help distinguish
capabilities that generalize across settings from
those dependent on particular representations or
interaction conventions.

\subsection{Limitations}
\label{sec:limitations}

\paragraph{Limited evaluation suite.}
Our evaluation uses 15 selected mazes covering every
non-empty combination of four additional mechanisms.
While this enables controlled comparisons across
mechanism configurations, the results may not
generalize to a broader distribution of layouts,
difficulty levels, or task environments.

\paragraph{No repeated evaluations.}
Each model--maze--interface configuration is evaluated
only once. Consequently, we cannot estimate run-to-run
variability or determine how reliably the observed
behaviors recur across independent executions.
Our findings characterize a fixed diagnostic suite
rather than population-level model performance.

\paragraph{Non-equivalent observation protocols.}
The five interfaces differ in more than their
presentation modality. Textual representations
explicitly encode spatial and mechanism states,
whereas visual interfaces require these properties
to be inferred from images. Furthermore, 2D provides
a continuously updated global view, while 3D
combines egocentric observations with a fixed initial
map. Performance differences therefore cannot be
attributed to modality or viewpoint alone.

\paragraph{Sensitivity to evaluation criteria.}
Observed completion rates depend partly on the
termination protocol. Some successful trajectories
are sensitive to stricter action caps and stall
thresholds, as shown in
Section~\ref{sec:planning_efficiency}.
Consequently, completion rates should be interpreted
alongside trajectory robustness rather than as
protocol-independent measures of competence.

\subsection{Future Work}
\label{sec:future_work}

Future iterations of MultiNet will extend the maze
substrate to probe more demanding forms of interactive
reasoning. Planned challenges include irreversible
decisions, longer dependency chains, orientation and
inventory tracking across non-local transitions, and
planning among multiple possible interaction sequences.
These extensions aim to distinguish failures arising
from local navigation or mechanism operation from
those requiring sustained state tracking, anticipation
of consequences, and longer-horizon planning.
Expanding the diversity of maze instances would
also enable more systematic evaluation across
task configurations and difficulty levels.

Beyond increasingly complex mazes, the broader
objective of MultiNet is to support evaluation of reasoning capabilities across different
interactive domains. We envision a collection of
environments that can be presented through multiple
domain projections, allowing
researchers to examine whether agent capabilities
remain consistent across observation protocols
and transfer to different task settings. The
open-source environment and interactive
demonstrations provide a foundation for extending
these evaluations through community contributions.

\section{Conclusion}
\label{sec:conclusion}

Building on the early preview to this benchmark, we extend a controlled
interactive maze substrate with compositional
mechanisms and evaluate three frontier models
across five textual and visual observation
interfaces. Our findings reveal substantial
representation-dependent differences in task
completion and execution behavior, with
trajectory-level analysis exposing difficulties
in navigation, mechanism interaction, and
planning that aggregate success rates can
obscure. These results highlight the importance
of evaluating interactive agents beyond task
completion and across different presentations
of the same underlying problem. MultiNet provides
a foundation for extending such evaluations to
more demanding reasoning challenges and,
ultimately, studying the generalization of
agent capabilities across diverse interactive
domains.

\bibliographystyle{unsrt}  
\bibliography{multinet}

\end{document}